\documentclass[letterpaper]{article} 
\usepackage{aaai2027}  
\usepackage[hyphens]{url}  
\usepackage{graphicx} 
\usepackage{natbib}  
\usepackage{caption} 
\usepackage{algorithm}
\usepackage{algorithmic}
\usepackage{amsmath}
\usepackage[table]{xcolor}
\usepackage{pifont}
\usepackage{newfloat}
\usepackage{listings}

\DeclareCaptionStyle{ruled}{labelfont=normalfont,labelsep=colon,strut=off} 
\floatstyle{ruled}
\newfloat{listing}{tb}{lst}{}
\floatname{listing}{Listing}

\usepackage{booktabs}

\title{AAAI Press Formatting Instructions \\for Authors Using \LaTeX{} --- A Guide}
\author{
    Written by AAAI Press Staff\textsuperscript{\rm 1}\thanks{With help from the AAAI Publications Committee.}\\
    AAAI Style Contributions by Peter Patel Schneider,
    Sunil Issar,\\
    J. Scott Penberthy,
    George Ferguson,
    Hans Guesgen,
    Francisco Cruz\equalcontrib\corresponding,
    Marc Pujol-Gonzalez\equalcontrib\corresponding
}
\affiliations{
    \textsuperscript{\rm 1}Association for the Advancement of Artificial Intelligence\\

    1101 Pennsylvania Ave, NW Suite 300\\
    Washington, DC 20004 USA\\
    proceedings-questions@aaai.org
}

\title{LEAP: Label-Efficient Evidence-Augmented Prompting for Annotation-Scarce Large-Label-Space In-Context Learning}

\author{
    Ruixuan Sun\textsuperscript{\rm 1},
    Fausto Giunchiglia\textsuperscript{\rm 1,2},
    Yingji Li\textsuperscript{\rm 1},
    Rui Song\textsuperscript{\rm 1}\corresponding,
    Hao Xu\textsuperscript{\rm 1}\corresponding
}

\affiliations{
    \textsuperscript{\rm 1}College of Computer Science and Technology,
Jilin University, Changchun, China\\
    \textsuperscript{\rm 2}Department of Information Engineering and Computer Science,\\
    University of Trento, Trento, Italy\\
    sunrx24@mails.jlu.edu.cn, fausto.giunchiglia@unitn.it,\\
    \{yingjili, songrui, xuhao\}@jlu.edu.cn
}

\begin{document}
\setcounter{secnumdepth}{2} 
\maketitle
\newcommand{\cmark}{\ding{51}}              
\newcommand{\xmark}{\textcolor{red}{\ding{55}}} 
\begin{abstract}
Large language models (LLMs) have shown strong in-context learning (ICL) abilities, but their performance remains limited in annotation-scarce classification tasks with large and fine-grained label spaces. Existing ICL methods mainly focus on demonstration retrieval while treating prediction over the full label space as a single-stage decision process. As the label space grows, this formulation introduces excessive label competition and makes fine-grained semantic distinctions increasingly difficult. In this paper, we propose \textbf{LEAP}, a \textbf{L}abel-\textbf{E}fficient \textbf{E}vidence-\textbf{A}ugmented \textbf{P}rompting framework for annotation-scarce large-label-space ICL. We reformulate this ICL task as a two-stage semantic reasoning problem. Instead of directly predicting labels from the entire label space, LEAP first localizes a compact candidate label set and then performs semantic boundary refinement within the reduced search space. In the first stage, a Query-Label Matching Retriever (QLMR) scores query-label pairs to recall a compact candidate label set with high gold-label coverage. Then, LEAP performs ICL within the recalled label space using demonstrations and label cards as label-level evidence for fine-grained discrimination. Experiments on seven datasets ranging from 28 to 451 labels and eight LLMs show that the accuracy of LEAP consistently outperforms the strongest baselines by 1.79\%--3.52\%. Extensive analyses further verify the complementary roles of candidate label localization and semantic boundary refinement, validating the effectiveness of the proposed two-stage reasoning framework.

\end{abstract}

\section{Introduction}
Large language models (LLMs) have demonstrated strong in-context learning (ICL) capabilities across a wide range of natural language processing tasks. By conditioning on input-output demonstrations provided in the prompt, ICL enables LLMs to perform downstream tasks without updating their parameters~\cite{brown2020language,li2023survey}, making it particularly appealing when full-scale supervised adaptation is costly. However, the effectiveness of ICL depends not only on the underlying capabilities of the LLM, but also critically on how the prompt is constructed. Prior studies have shown that ICL performance can be substantially affected by factors such as demonstration selection, example ordering, label verbalization, and input-label mappings~\cite{zhao2021calibrate,lu2022fantastically,liu2022makes,rubin2022learning,hu2026automatic,sun2025interpret,liu2025unraveling}.

Most existing ICL methods improve prompts through instance-level demonstration retrieval, typically selecting examples according to their semantic similarity to the query~\cite{liu2022makes,rubin2022learning,liu2025unraveling,xing2026tapguard}. However, in large-label-space settings, adequately covering the candidate labels often requires a substantially larger number of demonstrations, leading to increased context length and inference costs~\cite{song2023label}. Moreover, excessively long prompts may introduce redundant, noisy, or distracting information, thereby creating additional performance bottlenecks for effective in-context learning~\cite{milios2023context,bertsch2025context,zhang2025more,tang2025few,song2023measuring}. To address this issue, several methods first retrieve a subset of candidate labels, thereby reducing the number of labels that need to be considered during inference~\cite{vandemoortele2025haystack}. However, these approaches often produce candidate label sets containing highly similar or overlapping labels, increasing the difficulty of fine-grained label discrimination during inference~\cite{song2025causal,park2025dynamic}.

\begin{figure}[t]
\centering
\includegraphics[width=\linewidth]{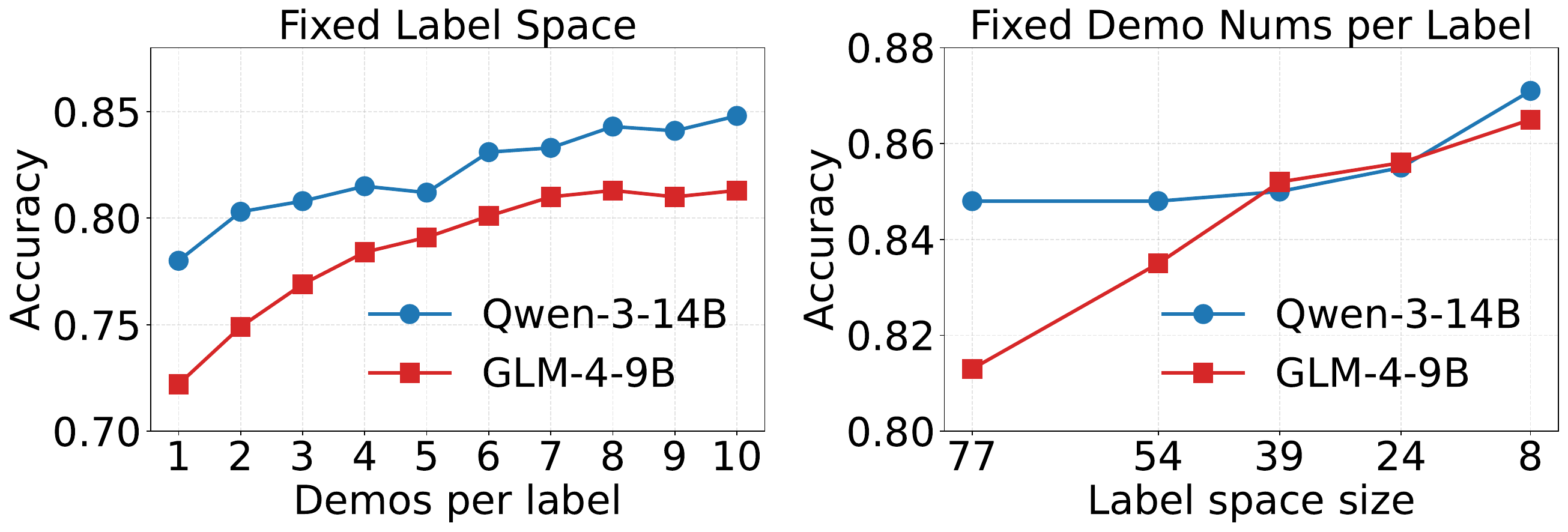}
\caption{Effects of demonstration quantity and oracle label-space size on ICL accuracy.}
\label{fig:pre}
\end{figure}

\begin{figure}[t]
\centering
\includegraphics[width=\linewidth]{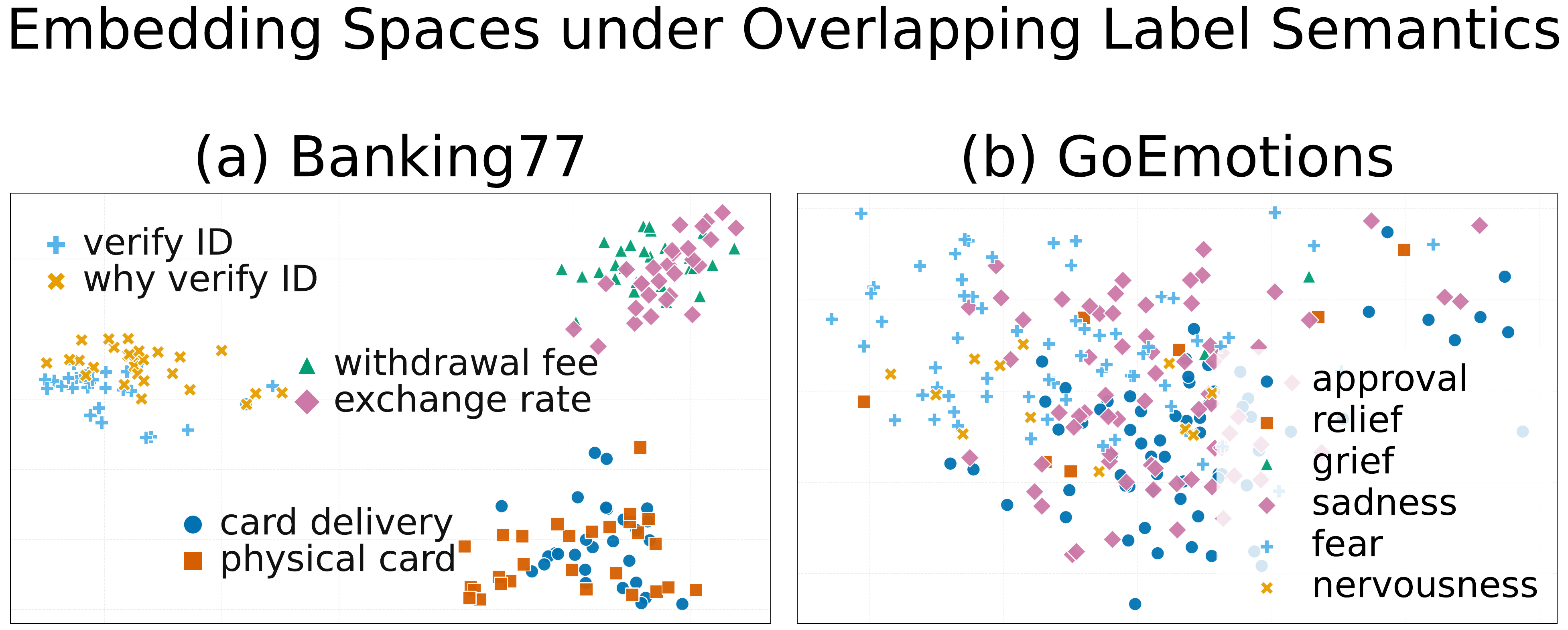}
\caption{Embedding distributions of semantically overlapping labels in Banking77 and GoEmotions.}
\label{fig:semantic_overlap}
\end{figure}

As illustrated in Figs.~\ref{fig:pre} and~\ref{fig:semantic_overlap}, our preliminary findings provide empirical evidence for these two challenges. Figure~\ref{fig:pre} shows that increasing the number of demonstrations per label improves ICL performance when the full label space is retained, but requires the total number of labeled examples to grow with the label space. By contrast, under an oracle setting in which the reduced label space contains the gold label, ICL accuracy continues to improve as the label space becomes more compact, despite using fewer demonstrations. This result confirms that performance is constrained not only by demonstration coverage, but also by the number of competing labels. However, label-space reduction alone does not eliminate the remaining ambiguity. As shown in Fig.~\ref{fig:semantic_overlap}, examples from closely related labels are heavily entangled in the embedding space, indicating that the labels retained after candidate retrieval may still be difficult to distinguish using instance-level similarity alone. These observations suggest that effective large-label-space ICL requires both a compact, high-recall candidate label set and explicit label-level evidence that clarifies the semantic distinctions and their fine-grained semantic boundaries among the retained candidates.

Motivated by these observations, we propose \textbf{LEAP}, a \textbf{L}abel-\textbf{E}fficient \textbf{E}vidence-\textbf{A}ugmented \textbf{P}rompting framework for annotation-scarce large-label-space ICL. LEAP explicitly decouples label-space search from label discrimination through two coupled stages. First, a Query-Label Matching Retriever (QLMR) scores query-label pairs rather than directly predicting class indices, producing a compact candidate set with high gold-label coverage. Second, LEAP performs candidate-constrained ICL using the same limited labeled pool as demonstrations and constructs label cards as label-level semantic evidence. Rather than merely extending label names, these cards first summarize coarse label semantics and then refine the decision boundaries of easily confused labels, supporting fine-grained discrimination within the recalled candidate space.

Experiments on seven large-label-space classification datasets and eight LLM backbones demonstrate that LEAP consistently improves ICL performance. Compared with the strongest baselines, LEAP achieves gains of 1.79--3.52 percentage points across different models, while its two stages provide complementary improvements in candidate recall and final discrimination. Our contributions are as follows:

\noindent\textbf{A two-stage framework for annotation-scarce large-label-space ICL.} We formulate prediction as a two-stage process that first narrows the label space and then performs evidence-enhanced discrimination within the resulting candidate set.

\noindent\textbf{High-recall candidate label retrieval.} We propose a QLMR that scores query-label pairs and gets a compact candidate label set with high gold-label coverage under limited labeled.

\noindent\textbf{Evidence-enhanced candidate discrimination.} We introduce a label-card construction method that derives label-level semantic evidence from limited examples and refines the boundaries of easily confused labels.

\section{Related Work}

\subsubsection{In-Context Learning}

In-context learning (ICL) enables large language models to adapt to downstream tasks by conditioning on a small number of input-output demonstrations, without updating model parameters~\cite{brown2020language}. Although ICL is effective in low-resource settings, its performance is highly sensitive to prompt construction. Prior work has shown that calibration, demonstration selection, example ordering, label verbalization, and input-label mappings can substantially affect model predictions~\cite{zhao2021calibrate,lu2022fantastically,xing2024ccdf,liu2022makes,sun2025interpret}. Among these factors, demonstration selection has been widely studied, with semantic retrieval being a common strategy for selecting examples similar to the test query~\cite{song2026retrieval,rubin2022learning,xu2026toward}.

Recent studies further extend ICL to tasks with large-label-space. Retrieval-based ICL has been shown to alleviate the difficulty of covering many labels within a limited prompt by providing a query-relevant local view of the label space~\cite{milios2023context}. Other analyses show that the effectiveness of demonstrations in large-label-space settings depends on label semantics, demonstration quality, model capability, and task difficulty, while excessive or noisy demonstrations may even degrade performance~\cite{li2024demonstrations,tang2025few,zhang2025more,li2025enhancing}. These findings suggest that large-label-space ICL requires not only useful demonstrations, but also a more focused and reliable decision space. Different from methods that only retrieve demonstrations, our work first constructs a query-specific candidate label space and then performs final ICL prediction within this reduced label domain.

\subsubsection{Many-shot In-Context Learning}

Recent long-context LLMs have enabled many-shot ICL, where a much larger number of demonstrations can be included in the prompt~\cite{agarwal2024many}. Existing studies show that adding more demonstrations can improve performance on some tasks, especially classification, but the benefit is not universal and may be limited by task type, demonstration quality, and long-context understanding ability~\cite{bertsch2025context,baek2025revisiting,zou2025many,song2026fake}. Benchmarks such as LongICLBench and ManyICLBench further show that large-label-space classification is a challenging setting for evaluating long-context ICL, since models must identify relevant label evidence from long and complex prompts~\cite{li2024long,zou2025many,song2025counterfactual}.

Another line of work aims to make many-shot ICL practical when labeled data are scarce, for example by using unlabeled or pseudo-labeled samples to expand the demonstration pool~\cite{chen2025maple}. These methods share the motivation of improving ICL under limited supervision, but they typically rely on additional unlabeled data or substantially longer prompts. In contrast, our work focuses on an annotation-scarce setting. Instead of increasing the number of demonstrations, we make fuller use of the limited labeled examples to recall candidate labels and provide evidence for final prediction, making ICL more suitable for large-label-space classification under annotation-scarce constraints.

\section{Methodology}
\subsection{Preliminaries}

We study annotation-scarce large-label-space ICL. Given an input query $x$ and a label space $\mathcal{Y}=\{y_1,\ldots,y_n\}$ with $n$ candidate labels, the goal is to predict the correct label $y^* \in \mathcal{Y}$ under limited supervision.

\noindent\textbf{Annotation-scarce setting.}
We assume that only a small number of labeled examples are available for each label. Specifically, each label $y \in \mathcal{Y}$ is associated with $s$ annotated instances, where $s$ is small. These examples form a shared annotation-scarce demonstration pool:
$D_{\text{few}} = \{(x_i, y_i)\}_{i=1}^{N}$, 
where $N = n \times s$ denotes the total number of labeled examples. This limited pool is the only supervision used throughout the framework, including candidate label recall, label representation construction, and ICL.

\noindent\textbf{Large-label-space.}
The label space $\mathcal{Y}$ is assumed to be large and semantically overlapping. Directly performing classification or generative prediction over the full label space can be difficult, especially when only $s$ examples per label are available. This motivates reducing $\mathcal{Y}$ into a compact query-specific candidate label space before final LLM inference.

\subsection{Overview}
\begin{figure*}[t]
    \centering
    \includegraphics[width=\linewidth]{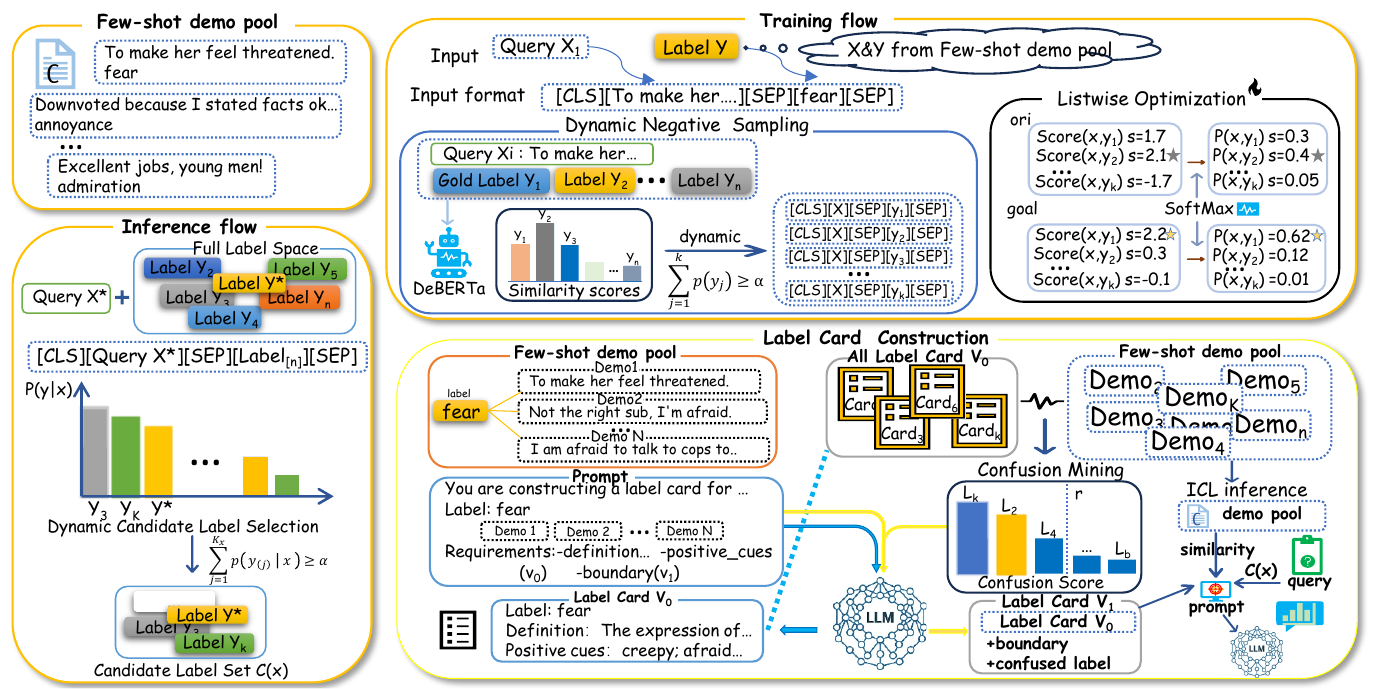}
    \caption{Overview of the proposed framework. The method consists of two stages: candidate label recall and label-card-augmented ICL. For clarity, candidate recall is decomposed into the training flow and inference flow in the figure. Given a few-shot demonstration pool, training learns a QLMR, while inference uses the trained retriever to construct a compact candidate label space for each test query. In the second stage, label cards are constructed from the same few-shot demonstrations and used as label-level instructions to guide the final LLM prediction within the recalled candidate label space.}
    \label{fig:model}
\end{figure*}

As shown in Figure~\ref{fig:model}, LEAP fully exploits the limited few-shot demonstration pool across two steps: candidate label recall and label card construction. It first trains a Query-Label Matching Retriever (QLMR) from a few labeled examples and applies dynamic Top-$K$ selection to recall a compact candidate label domain. Then, task-specific label cards and in-domain retrieved demonstrations are constructed from the same few-shot pool to enrich the recalled label domain. Finally, the LLM performs generative classification within this focused label domain rather than the full label space.

\subsection{Stage 1: QLMR for Candidate Label Recall}

We introduce a lightweight candidate label recall module that constructs a compact yet high-recall label subset for each input query. The proposed model is built upon DeBERTa and explicitly learns the matching relationship between a query $x$ and a label $y$. Specifically, we construct a query-label pair in the form of \([\mathrm{CLS}] \; x \; [\mathrm{SEP}] \; y \; [\mathrm{SEP}]\). The model outputs a matching score $s(x,y)$, which measures the compatibility between $x$ and $y$.

\begin{minipage}{0.48\linewidth}
\begin{equation}
\sum_{j=1}^{k} p(y_j^- \mid x_i) \ge \alpha_{\text{neg}} .
\label{eq:prob}
\end{equation}
\end{minipage}
\hfill
\begin{minipage}{0.43\linewidth}
\begin{equation}
\sum_{j=1}^{K_x} p(y_{(j)} \mid x) \ge \alpha .
\label{eq:loss}
\end{equation}
\end{minipage}

\noindent\textbf{Dynamic Negative Sampling.} To focus on hard semantic boundaries, we propose a dynamic negative sampling strategy. For each training instance $(x_i, y_i)$, we compute semantic similarity scores between the query and all labels and rank negative labels as \(y_1^-, y_2^-, \dots, y_m^-\). Then, we select hard negatives by accumulating probability mass and choose the smallest subset that satisfies the constraint in Eq.~\ref{eq:prob}, where $\alpha_{\text{neg}}$ is a cumulative confidence threshold that controls how many high-scoring negative labels are retained. The resulting negative set is denoted as $N_i = \{y_1^-, \dots, y_k^-\}$.

\noindent\textbf{Listwise Optimization.} For each query $x_i$, we construct a candidate group $G_i = \{y_i\} \cup N_i$. We define a listwise softmax objective over this group:
\[
P(y_i \mid x_i, G_i) =
\frac{\exp(s(x_i, y_i))}{\sum_{y \in G_i} \exp(s(x_i, y))}.
\]
The training loss is then defined as:$\mathcal{L} = - \sum_i \log P(y_i \mid x_i, G_i).$ Unlike classification models, our approach learns a query-label matching function between query and labels.

\noindent\textbf{Inference over Full Label Space.} At inference time, each query is paired with all labels in $\mathcal{Y}$, i.e., $(x, y_1), (x, y_2), \dots, (x, y_n)$. The model computes matching scores $s(x,y)$ for all label pairs and produces a ranking: $\mathrm{rank}(x) = [y_{(1)}, y_{(2)}, \dots, y_{(n)}]$.

\noindent\textbf{Dynamic Candidate Label Selection.} We define label probabilities using softmax over matching scores: $p(y \mid x) = \mathrm{softmax}(s(x, y))$. Then we form the candidate label set according to the probability accumulation strategy defined in Eq.~\ref{eq:loss}, where \(\alpha\) denotes the cumulative confidence threshold, controlling how much probability mass should be covered by the selected candidate labels for each query. The resulting size $K_x$ is then constrained within a valid range:
$K_x \in [K_{\min}, K_{\max}]$. Thus, the final candidate label set is:
$C(x) = \{y_{(1)}, y_{(2)}, \dots, y_{(K_x)}\}$.

\subsection{Stage 2: Label-Evidence Enhanced ICL}

Given the candidate label set $C(x)$ produced by Stage 1, we further perform label-evidence enhanced in-context learning to enable fine-grained discrimination within a focused label space. This stage consists of two components: (i) task-specific label card construction; (ii) in-domain demonstration selection with prompt-based reasoning.

\noindent\textbf{(i) Task-Specific Label Card Construction.} This process yields task-specific, confusion-aware label representations. For each label $y$, we construct a set of few-shot instances from the shared demonstration pool: $D_y = \{x_1, x_2, \dots, x_t\}$, where $D_y \subset D_{\text{few}}$. These instances are used to generate label cards via a large language model (Qwen3.7-Max), which provides structured semantic descriptions of each label. The prompts for label card generation are provided in Appendix~\ref{app:details}.

 \noindent\textbf{Coarse Card Generation.} We first generate an initial label card $v_0(y)$ using only label-specific demonstrations. The LLM is prompted to produce \textit{definition} $\mathcal{D}e_y$ and \textit{positive cues} $\mathcal{P}_y$. At this stage, no boundary modeling is introduced, since the model lacks cross-label contrastive evidence.

\noindent\textbf{Confusion Mining via Replay Matching.}
To identify easily confused labels, we replay each demonstration $(x_i,y_i)$ as a pseudo-query and match $x_i$ against coarse label cards. Let $R_b(x_i)$ denote the top-$b$ retrieved labels. For each non-ground-truth label $y_j \in R_b(x_i)$, we accumulate a rank-discounted confusion score:
$
M_{y_i,y_j}
\mathrel{+}=
\frac{1}
{\log_2\left(\operatorname{rank}(y_j\mid x_i)+2\right)},
$
where $\operatorname{rank}(y_j\mid x_i)$ denotes the zero-based rank of $y_j$ in $R_b(x_i)$. Higher-ranked labels receive larger weights, while labels repeatedly retrieved by demonstrations of a gold label accumulate higher scores. Thus, $M_{y_i,y_j}$ jointly captures the frequency and strength of the confusion from $y_i$ to $y_j$. For each label $y$, we select the top-$r$ labels with highest $M_{y,y'}$ values to form its confusion set $\mathcal{H}(y)$, with $r=3$ by default.

\noindent\textbf{Boundary Refinement.} Based on the mined confusion set, we refine label cards by providing the LLM with the original label semantics, few-shot examples, confusable label descriptions and evidence from replay matching. The model is required to generate a refined label boundary $\mathcal{B}_y$. Finally, the final label card is constructed as: 
\(
\text{Card}(y) = (\mathcal{D}e_y, \mathcal{P}_y, \mathcal{B}_y). 
\)

\noindent\textbf{(ii) In-Domain Demonstration Selection.} Given the candidate label set $C(x)$ from Stage 1, we restrict all in-context demonstrations to labels within this set. Specifically, we select demonstrations from the shared pool $D_{\text{few}}$ such that their labels belong to $C(x)$. For each query, we compute the embedding similarity between the query and candidate instances, denoted as $\operatorname{sim}(x,x_i)$. The top-$d$ most similar examples are selected as in-context demonstrations, where $d$ denotes the preset demonstration budget. If fewer than $d$ candidate demonstrations are available, all available examples are used. The LLM is required to output a single label from $C(x)$ without additional explanation.


\subsection{Decomposition Perspective of LEAP}
Beyond the implementation details, we interpret LEAP as a decomposition of few-shot in-context learning into two complementary forms of evidence utilization. Specifically, \textbf{Stage 1} performs \textit{label-space focusing}, which maps the original large-label-space $\mathcal{Y}$ into a compact, query-dependent candidate set $C(x)$, thereby reducing the search complexity of downstream inference. \textbf{Stage 2} performs \textit{label-evidence enhancement}, where the same limited demonstrations are reused to construct structured label representations and in-context reasoning signals, including task-specific label cards and in-domain demonstrations.

From this perspective, LEAP decomposes few-shot supervision into: (i) label-space evidence for reducing prediction complexity; (ii) label-level semantic evidence for improving discrimination. This decomposition enables few-shot demonstrations to simultaneously support label selection and label reasoning within a unified in-context learning framework.

\section{Experiment}

\noindent\textbf{Datasets.} We conduct experiments on the following seven commonly used large-label-space datasets, whose label spaces range from 28 to 451 classes: Banking77~\cite{Casanueva2020}, GoEmotions~\cite{demszky2020goemotions}, HWU64~\cite{liu2021benchmarking}, HuffPost~\cite{misra2022news}, MASSIVE\_en~\cite{fitzgerald2023massive}, CLINC150~\cite{larson2019evaluation}, and Redwood~\cite{larson2022redwood}. For all datasets, to simulate a resource-constrained few-shot scenario, we adopted a unified setting in the main experiments, where only 10 labeled examples are available for each label. These examples are used as the available demonstration pool for subsequent candidate label recall and ICL inference.

\noindent\textbf{Models.}  We evaluate eight LLMs in total, consisting of six locally deployed models and two API-based models. 
The locally deployed models span different parameter scales and model families, including \texttt{Llama-3.2-3B}, \texttt{Qwen3-8B-unsloth-bnb-4bit} (hereafter referred to as \texttt{Qwen3-8B}), \texttt{GLM-4-9B-Chat}, \texttt{Gemma-4-12B-it}, \texttt{Qwen3-14B}, and \texttt{Qwen3-30B-A3B-Instruct-2507}. 
To further assess the generality of our method on closed-source models, we also include two API-based models, \texttt{GLM-4.7} and \texttt{GPT-5.4-nano}. 
The local model checkpoints are downloaded from HuggingFace, and the API-based models are queried through their official interfaces.

\noindent\textbf{Baselines.} In our experiments, we consider several baselines to compare different ICL settings and example utilization strategies under the same resource-constrained scenario. For a fair comparison, all methods that require demonstrations construct their demonstration pool from the same low-resource training set, and the number of demonstrations included in prompt is kept identical across methods. We compare our approach against the following baseline methods: \textbf{(i) Zero-shot}: This method provides only the task instruction and full-label space to the LLM, without any demonstrations. \textbf{(ii) Random}: This baseline randomly samples 30 demonstrations from the same few-shot demonstration pool for each query, using seed 100. \textbf{(iii) Embedding-Retrieval}: Following prior retrieval-based ICL methods for large-label-space text classification~\cite{tang2025few,milios2023context}, this baseline retrieves demonstrations from the same few-shot demonstration pool according to the semantic similarity between the test query and candidate demonstrations. We evaluate this baseline under different numbers of demonstrations, ranging from few-shot to many-shot settings, with the number of retrieved demonstrations varying from 5 to 70. \textbf{(iv) DeBERTa-Classifier}: This baseline fine-tunes \texttt{DeBERTa-v3-base} as a standard classifier over the full label space, where the model takes only the input query and directly predicts the label through a classification head. In addition, we further analyze our QLMR in the ablation study, evaluating both its direct prediction ability and its candidate label recall performance under Top-5, Top-10, Top-20, and our dynamic selection strategy. \textbf{(v) MAPLE}: We adapt MAPLE by applying its graph-based adaptive demonstration selection to our gold-labeled few-shot demonstration pool~\cite{chen2025maple}. 
This adaptation is suitable because all methods use the same labeled demonstration pool, while reproducing MAPLE's pseudo-label generation stage would introduce extra noise and confound the comparison. 
Thus, we retain MAPLE's core adaptive selection mechanism while keeping the comparison controlled and fair.

\noindent\textbf{Settings.}
We use \texttt{DeBERTa-v3-base} as the QLMR. The retriever is trained for 10 epochs with a learning rate of \(2 \times 10^{-5}\), gradient accumulation steps of 4, and a dynamic negative sampling threshold \(\alpha_{\text{neg}}=0.90\). During the retriever inference stage, we use a cumulative probability threshold \(\alpha=0.90\) to determine the candidate label set, with the minimum \(K_{\min}\) and maximum \(K_{\max}\) numbers of candidate labels set to 5 and 20, respectively. We use \texttt{all-MiniLM-L6-v2} as the embedding model for both demonstration retrieval and label-card matching. In confusion mining, we retrieve Top-\(b\) matched labels for each replayed demonstration, with \(b=10\) by default. To ensure a fair comparison, we limit the number of demonstrations to 30 for all methods in the main experiments, except for zero-shot settings. All experiments run with seed 100. Due to space limitations, demonstration templates and detailed dataset information are provided in Appendix~\ref{app:details}.

\noindent\textbf{Evaluation Metrics.}
We use accuracy for final single-label classification. Candidate
label generation is evaluated by gold-label recall and average
candidate-set size, which measure label retention and compression,
respectively.

\subsection{Results} \label{sec:results}
\begin{table*}[!t]
  \centering
  \small
  \setlength\tabcolsep{7pt}
  \renewcommand{\arraystretch}{0.4}
    \begin{tabular}{cccccccc|c}
          \toprule
          Models & Banking77  & GoEmotions & HWU64  & HuffPost  & MASSIVE\_en  & CLINC150  & Redwood  & \multicolumn{1}{l}{Average} \\ \midrule
    \rowcolor[rgb]{ .859,  .859,  .859} \multicolumn{9}{c}{\texttt{DeBERTa}} \\
    DeBERTa-Classifier    & 82.82  & 17.49  & 89.12  & 18.31  & 71.33  & 92.31 & 62.19    & 61.94  \\
    QLMR*   & 83.70  & 34.86  & 88.42  & 38.39  & 77.55  & 93.44    & 83.40 & 71.39 \\
    \rowcolor[rgb]{ .859,  .859,  .859} \multicolumn{9}{c}{\texttt{Llama-3.2-3B}} \\
    Zero-shot   & 49.55  & 22.51  & 66.88  & 27.73  & 55.60  & 68.76  & 36.98 & 46.86 \\
    Random   & 59.90  & 19.91  & 68.73  & 32.12  & 65.05  & 73.89    & 47.50 & 52.44 \\
    Embedding-Retrieval    & 87.44  & 22.94  & 88.27  & 39.54  & 76.80  & 94.56  & 86.83  & 70.91  \\
    MAPLE    & 83.15  & 22.94  & 86.42  & 38.93  & 76.90  & 93.24    & 83.63 & 69.32 \\
    LEAP*   & 88.02  & 34.87  & 90.00  & 43.09  & 79.93  & 94.87 & 87.68   & \textbf{74.07}  \\
    \rowcolor[rgb]{ .859,  .859,  .859} \multicolumn{9}{c}{\texttt{Qwen3-8B}} \\
    Zero-shot   & 63.93  & 27.43  & 79.65  & 33.69  & 71.57  & 78.02  & 46.61  & 57.27  \\
    Random   & 67.40  & 28.32  & 79.38  & 32.24  & 74.18  & 81.42  & 50.63  & 59.08  \\
    Embedding-Retrieval    & 88.15  & 30.46  & 88.88  & 40.6  & 81.59  & 95.53 & 87.49   & 73.24  \\
    MAPLE    & 88.44  & 29.50  & 89.92  & 39.87  & 82.07  & 95.93   & 88.64 & 73.48 \\
    LEAP*   & 88.21  & 42.05  & 90.19  & 43.84  & 83.02  & 96.36 & 89.09   & \textbf{76.11}  \\
    \rowcolor[rgb]{ .859,  .859,  .859} \multicolumn{9}{c}{\texttt{Qwen3-14B}} \\
    Zero-shot   & 68.70  & 27.17  & 80.65  & 35.43  & 75.75  & 84.87 & 58.92   & 61.64  \\
    Random   & 73.60  & 26.41  & 82.77  & 35.29  & 78.06  & 87.13 & 63.07   & 63.76  \\
    Embedding-Retrieval    & 88.18  & 28.61  & 90.69  & 41.61  & 83.83  & 97.04 & 89.11   & 74.15  \\
    MAPLE    & 88.25  & 28.74  & 91.15  & 40.62  & 83.83  & 96.93 & 89.87   & 74.20  \\
    LEAP*   & 88.60  & 43.22  & 91.96  & 43.46  & 84.41  & 96.69  & 89.37  & \textbf{76.82}  \\
    \rowcolor[rgb]{ .859,  .859,  .859} \multicolumn{9}{c}{\texttt{Qwen3-30B-A3B-Instruct-2507}} \\
    Zero-shot   & 71.17  & 28.61  & 82.15  & 37.80  & 78.43  & 86.36  & 59.93  & 63.49  \\
    Random   & 74.97  & 25.99  & 83.12  & 40.08  & 79.11  & 88.49  & 64.81  & 65.22  \\
    Embedding-Retrieval    & 88.02  & 27.08  & 90.77  & 43.95  & 83.66  & 96.58 & 89.02   & 74.15  \\
    MAPLE    & 88.83  & 27.36  & 90.88  & 43.65  & 83.22  & 96.71  & 89.30  & 74.28  \\
    LEAP*   & 88.60  & 38.30  & 91.15  & 44.07  & 83.76  & 96.87  & 89.72  & \textbf{76.07}  \\
    \rowcolor[rgb]{ .859,  .859,  .859} \multicolumn{9}{c}{\texttt{Gemma-4-12B-it}} \\
    Zero-shot   & 74.03  & 30.96  & 80.00  & 38.51  & 76.83  & 79.31  & 56.49 & 62.30 \\
    Random   & 73.96  & 32.27  & 82.88  & 40.39  & 78.74  & 78.33    & 62.66 & 64.18 \\
    Embedding-Retrieval    & 85.58  & 17.54  & 88.46  & 43.93  & 83.42  & 82.58  & 80.06  & 68.80  \\
    MAPLE    & 85.94  & 31.63  & 88.85  & 43.81  & 84.10  & 82.62  & 80.43  & 71.05  \\
    LEAP*   & 86.20  & 36.95  & 90.04  & 43.67  & 82.47  & 95.27 & 87.37   & \textbf{74.57}  \\
    \rowcolor[rgb]{ .859,  .859,  .859} \multicolumn{9}{c}{\texttt{GLM-4-9B-Chat}} \\
    Zero-shot   & 62.53  & 31.66  & 73.62  & 33.34  & 74.29  & 72.98  & 35.36  & 54.83  \\
    Random   & 66.59  & 28.19  & 76.38  & 35.85  & 76.56  & 77.51    & 47.73 & 58.40 \\
    Embedding-Retrieval    & 85.97  & 28.47  & 89.73  & 40.9  & 82.37  & 95.93  & 87.56  & 72.99  \\
    MAPLE    & 85.06  & 28.41  & 90.19  & 41.21  & 83.25  & 95.56  & 87.43  & 73.02  \\
    LEAP*   & 86.69  & 39.35  & 91.23  & 42.08  & 82.74  & 96.13  & 88.32  & \textbf{75.22}  \\
    \rowcolor[rgb]{ .859,  .859,  .859} \multicolumn{9}{c}{\texttt{glm-4.7}} \\
    Zero-shot   & 67.80  & 29.80  & 75.00  & 34.60  & 82.20  & 80.60  & 43.20  & 59.03  \\
    Random   & 70.20  & 25.80  & 71.00  & 31.00  & 79.80  & 82.60  & 46.60  & 58.14  \\
    Embedding-Retrieval    & 86.20  & 28.60  & 92.00  & 37.20  & 78.60  & 93.80 & 88.40   & 72.11  \\
    MAPLE    & 84.00  & 29.60  & 93.60  & 34.80  & 80.20  & 95.00  & 88.20  & 72.20  \\
    LEAP*   & 86.80  & 41.80  & 92.20  & 40.00  & 82.20  & 95.60 & 88.80   & \textbf{75.34}  \\
    \rowcolor[rgb]{ .859,  .859,  .859} \multicolumn{9}{c}{\texttt{GPT-5.4-nano}} \\
    Zero-shot   & 74.60  & 32.80  & 74.80  & 35.80  & 85.80  & 86.60  & 75.00  & 66.49  \\
    Random   & 78.60  & 30.00  & 76.80  & 37.60  & 84.40  & 86.60  & 74.60  & 66.94  \\
    Embedding-Retrieval    & 92.40  & 30.20  & 88.20  & 42.40  & 88.80  & 97.20  & 92.00  & 75.89  \\
    MAPLE    & 91.60  & 31.00  & 88.60  & 42.20  & 89.80  & 97.20  & 93.80  & 76.31  \\
    LEAP*   & 91.00  & 44.80  & 88.20  & 44.80  & 90.00  & 97.40 & 95.00   & \textbf{78.74}  \\
    \bottomrule
    \end{tabular}%
\caption{Comparison of cross-dataset results (\%) of different methods on different LLMs.  \textbf{Bold} indicates the best average result within each model group. 
* denotes the proposed method, whose overall improvement over the baseline MAPLE is significant under a paired Wilcoxon signed-rank test over all model-dataset pairs (\(p\leq 1.53\times10^{-7}\)).}
  \label{tab:r1}%
\end{table*}%
According to Table~\ref{tab:r1}, LEAP achieves strong performance across datasets and LLM backbones. For API-based models, we evaluate all methods on the same randomly sampled 500 test instances per dataset with seed 100 to reduce inference cost and ensure fair comparison. For the DeBERTa-based results, the QLMR substantially outperforms the conventional query-only classifier, indicating that the gain comes from reformulating label prediction as query-label matching rather than using DeBERTa as an encoder. 
By explicitly comparing a query with each candidate label, the retriever provides a more reliable signal for constructing compact candidate label spaces under limited supervision.

When combined with ICL, LEAP achieves the best average performance for all evaluated LLMs. 
Compared with the strongest baseline under each model, LEAP brings an average improvement of about 2.69 points. 
This gain mainly comes from two complementary effects: the retriever filters out irrelevant labels before prompting, while the label card provides semantic and boundary evidence for the remaining candidates. 
As a result, the LLM can make predictions in a smaller and more informative decision space.

The improvement is more pronounced on difficult datasets such as GoEmotions, where labels are fine-grained and semantically overlapping, while easier datasets such as CLINC150 leave less room for improvement. 
Although stronger LLMs generally improve overall accuracy, model capacity alone is not sufficient to resolve large-label-space ambiguity. 
These results show that compact candidate retrieval and label-card-enhanced decision evidence are important for reliable ICL under limited labeled demonstrations.

\subsection{Analysis}

\noindent\textbf{Candidate Label Recall Analysis. }
We first analyze the effectiveness of the QLMR. As shown in Table~\ref{tab:abl1}, QLMR consistently achieves higher gold label recall than the conventional query-only DeBERTa classifier under fixed Top-$K$ settings. This suggests that the improvement comes not merely from the DeBERTa encoder, but from explicitly modeling query-label matching. Instead of predicting over the entire label space with a classification head, our retriever jointly encodes the query and each candidate label name, and ranks labels by their matching scores, which is more suitable for large-label-space few-shot scenarios. We further compare fixed Top-$K$ selection with dynamic candidate selection. Unlike fixed Top-$K$, which assigns the same candidate size to all queries, dynamic selection adapts the candidate size according to the score distribution of each instance. Under dynamic selection, our retriever achieves 92.27\% recall with only 5.90 labels on average, while the query-only DeBERTa classifier requires 10.04 labels to achieve a gold-label recall of 89.86\%. This shows that the proposed retriever improves both gold-label recall and candidate label space efficiency.

\begin{table}[t]
  \centering
  \small
  \setlength\tabcolsep{5pt}
  \renewcommand{\arraystretch}{0.4}
    \begin{tabular}{c|c|c} \toprule
          & \texttt{DeBERTa-Classifier} & \texttt{QLMR}  \\ \midrule
    Top-5   & 77.79  & 90.66 \\
    Top-10  & 84.65  & 95.47 \\
    Top-20  & 93.24  & 98.18 \\
    Dynamic & 89.86\textcolor{red}{$_{\cdot 10.04}$}  & 92.27\textcolor{red}{$_{\cdot 5.90}$} \\ \bottomrule
    \end{tabular}
    \caption{Candidate label recall analysis. The subscript in the Dynamic row denotes the average candidate label space size. Additional details are provided in Appendix~\ref{app:abl}.}
  \label{tab:abl1}
\end{table}

\noindent\textbf{Impact of Labeled Shots. }
We further analyze how the number of labeled demonstrations per class affects LEAP. In the main experiments, we use 10 labeled examples per class. Here, we vary the number of labeled examples from 1 to 20 and report the average results across all datasets.

\begin{figure}[t]
\centering
\includegraphics[width=\linewidth]{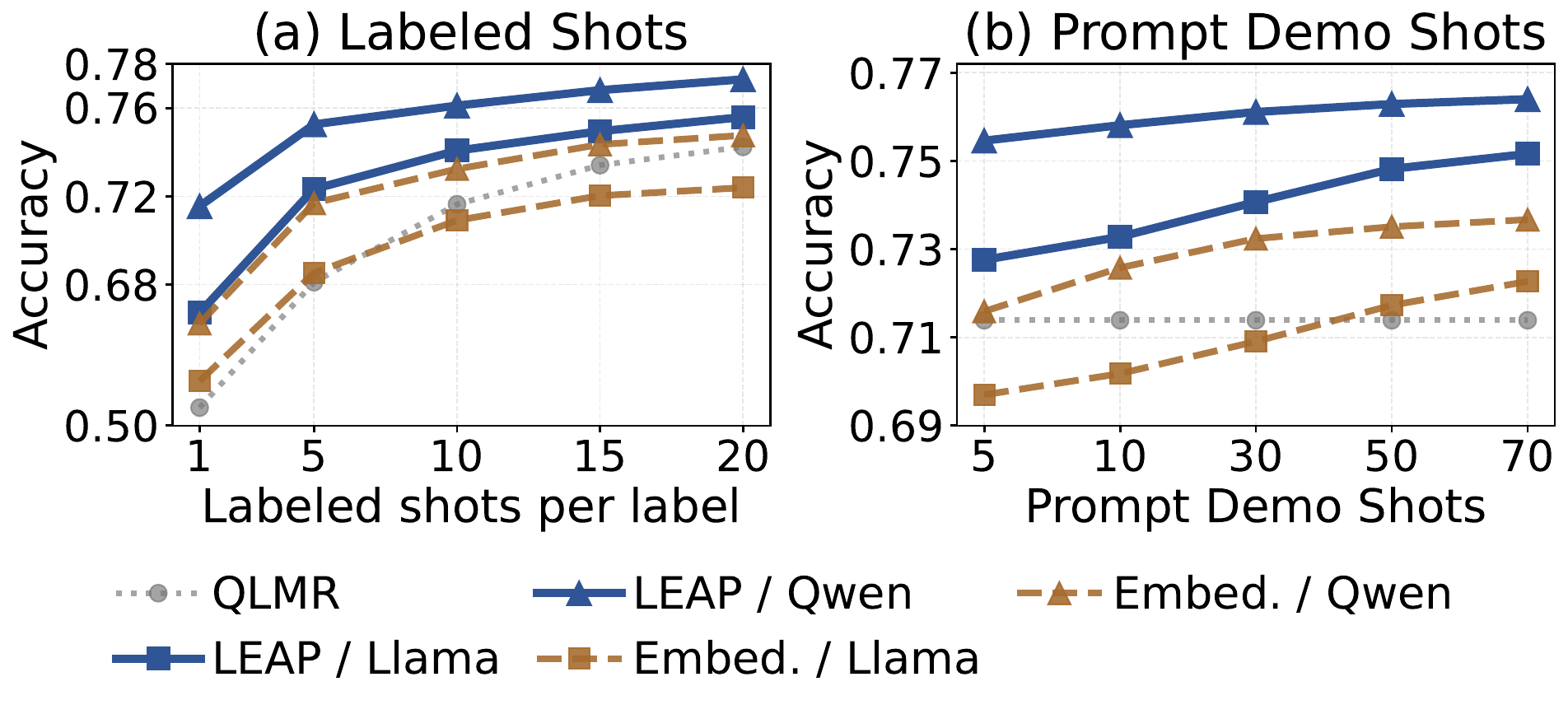}
\caption{Impact of labeled shots and in-context demonstration shots on average ICL accuracy across all datasets using Qwen3-8B and Llama-3.2-3B. The left panel varies the number of labeled examples per class used for retriever training and demonstration pool construction, while the right panel varies the number of demonstrations included in the prompt. Additional details are provided in Appendix~\ref{app:abl}.}
\label{fig:shot_analysis}
\end{figure}

Figure~\ref{fig:shot_analysis}(a) shows that increasing the number of labeled examples consistently improves the QLMR, indicating that the retriever can effectively exploit additional supervision. The final ICL performance also follows an overall upward trend for both Llama-3.2-3B and Qwen3-8B. This suggests that better QLMR not only improves retrieval accuracy but also provides a stronger candidate label space for ICL inference. Compared with the Embedding-Retrieval baseline, LEAP achieves higher accuracy under almost all shot settings. The advantage is especially clear in the low-shot regime, where the limited demonstration pool makes pure embedding-based retrieval less reliable. As the number of shots increases, both methods improve, but LEAP maintains a consistent margin, showing that label-space compression and label-card enhanced decision making remain beneficial even when more labeled demonstrations are available. The performance gains gradually become smaller at higher shot numbers, suggesting a saturation effect once the retriever and demonstration pool become sufficiently informative.

\noindent\textbf{Impact of Demonstration Shots in the Prompt. }
We further study the effect of the number of in-context demonstrations by varying the prompt budget among 5, 10, 30, 50, and 70 shots. When the candidate-restricted demonstration pool contains fewer than the preset number of shots, we use all available in-domain demonstrations. As shown in Figure~\ref{fig:shot_analysis}(b), both LEAP and the Embedding Retrieval baseline improve when the number of demonstrations increases from 5 to 30, but the gains become marginal beyond 30 shots. This suggests that simply adding more demonstrations has a limited effect once the prompt already contains sufficient task evidence. More importantly, LEAP consistently outperforms Embedding Retrieval under the same demonstration budget for both Llama-3.2-3B and Qwen3-8B. At 30 shots, LEAP improves the average accuracy from 70.91 to 74.07 on Llama-3.2-3B, and from 73.24 to 76.11 on Qwen3-8B. These results indicate that the improvement of LEAP does not merely come from using longer prompts, but from more effectively organizing the prompt through compact candidate label spaces and label-card-enhanced decision evidence.


\noindent\textbf{Label Card Ablation Study.}
We conduct ablation experiments on the Label Card, which consists of three components: Definition $\mathcal{D}e_y$, Positive Cues $\mathcal{P}_y$, and Boundary $\mathcal{B}_y$. Definition describes the core semantics of a label; Positive Cues summarize task-specific patterns from few-shot demonstrations; Boundary provides discriminative criteria for distinguishing the target label from easily confused labels. Removing all three components does not remove first-stage candidate label localization; it retains the QLMR-recalled candidate set and performs ICL only with retrieved demonstrations, thus measuring the effect of label-space reduction alone. Table~\ref{tab:abl2} reports the average results across all datasets. Full LEAP achieves the best performance on both Llama-3.2-3B and Qwen3-8B, while removing any component leads to a performance drop. Removing the entire Label Card causes the largest degradation, with drops of 1.09 and 2.08 points, showing that label-level semantic evidence provides benefits beyond candidate label localization. Among the three components, Boundary contributes the most: removing $\mathcal{B}_y$ leads to drops of 0.31 and 0.71 points. This suggests that after QLMR narrows the candidate label space, the main challenge is to distinguish semantically similar labels, where explicit semantic boundaries are especially useful.

\begin{figure}[t]
\centering
\includegraphics[width=\linewidth]{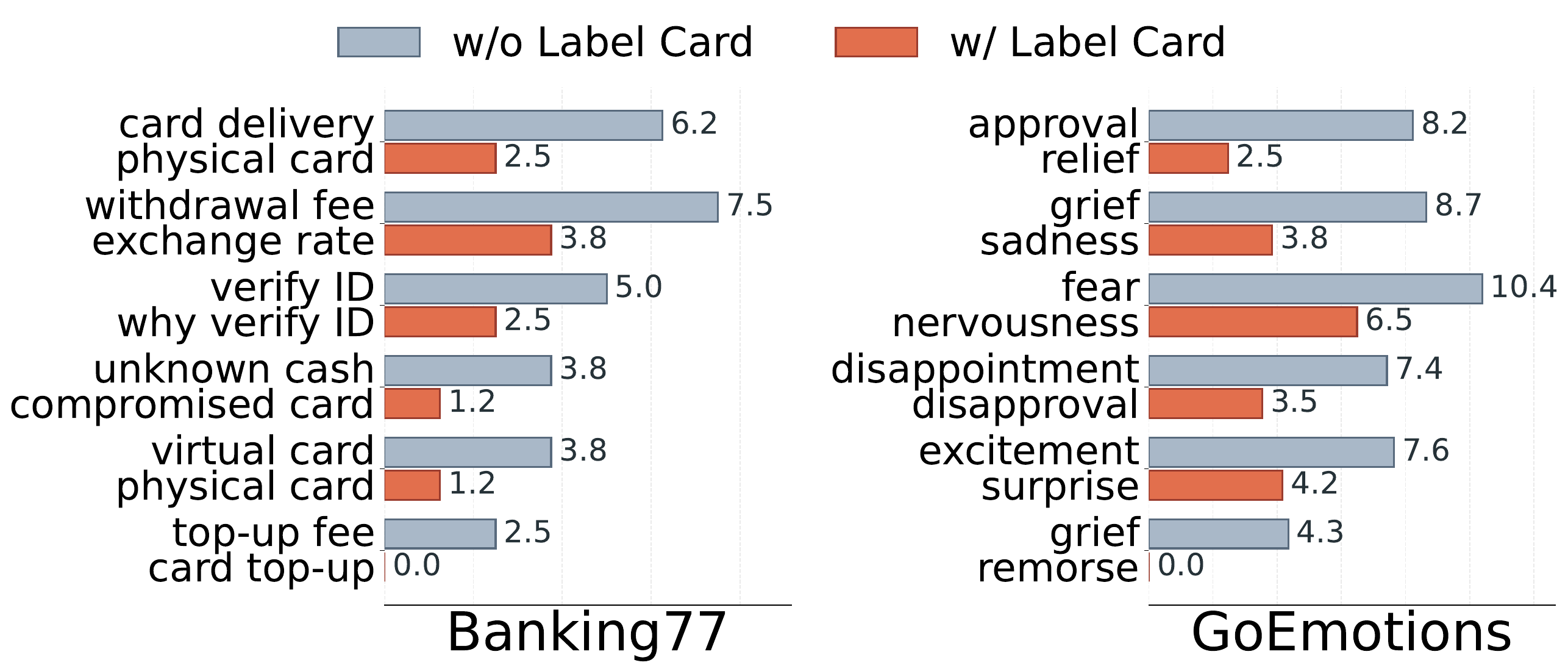}
\caption{Pairwise confusion rates before and after adding Label Cards. Lower confusion rates with Label Cards indicate reduced errors between semantically similar labels.}
\label{fig:labelcardana}
\end{figure}

To further illustrate this effect, Figure~\ref{fig:labelcardana} compares pairwise confusion rates before and after adding Label Cards on representative confusing label pairs. The confusion rates decrease after introducing Label Cards, indicating that the additional label-level evidence helps reduce errors between semantically overlapping labels. Definition and Positive Cues bring smaller but consistent gains, suggesting that semantic explanations and task-specific positive evidence provide complementary support.

\begin{table}[t]
  \centering
  \small
  \setlength\tabcolsep{7pt}
  \renewcommand{\arraystretch}{0.5}
  \begin{tabular}{ccc|cc}
    \toprule
    $\mathcal{D}e_y$ & $\mathcal{P}_y$ & $\mathcal{B}_y$ 
    & \texttt{Llama-3.2-3B} & \texttt{Qwen3-8B} \\
    \midrule
    \xmark & \xmark & \xmark 
    & 72.98\textcolor{red}{$_{\downarrow 1.09}$}  
    & 74.03\textcolor{red}{$_{\downarrow 2.08}$}  \\

    \xmark & \cmark & \cmark 
    & 73.85\textcolor{red}{$_{\downarrow 0.22}$}  
    & 75.98\textcolor{red}{$_{\downarrow 0.13}$}  \\

    \cmark & \xmark & \cmark 
    & 74.04\textcolor{red}{$_{\downarrow 0.03}$}  
    & 75.93\textcolor{red}{$_{\downarrow 0.18}$} \\

    \cmark & \cmark & \xmark 
    & 73.76\textcolor{red}{$_{\downarrow 0.31}$}  
    & 75.40\textcolor{red}{$_{\downarrow 0.71}$}  \\

    \cmark & \xmark & \xmark 
    & 73.75\textcolor{red}{$_{\downarrow 0.32}$}  
    & 75.08\textcolor{red}{$_{\downarrow 1.03}$} \\

    \xmark & \cmark & \xmark 
    & 73.61\textcolor{red}{$_{\downarrow 0.46}$}  
    & 74.76\textcolor{red}{$_{\downarrow 1.35}$} \\

    \xmark & \xmark & \cmark 
    & 73.63\textcolor{red}{$_{\downarrow 0.44}$}  
    & 75.74\textcolor{red}{$_{\downarrow 0.37}$} \\

    \cmark & \cmark & \cmark 
    & 74.07  
    & 76.11  \\
    \bottomrule
  \end{tabular}
  \caption{Label card ablation results averaged over all datasets.}
  \label{tab:abl2}
\end{table}

\section{Conclusion}
This paper proposes LEAP to improve annotation-scarce large-label-space ICL. 
LEAP uses few-shot labeled examples to train a QLMR for compact candidate label space construction and to generate task-specific Label Cards. 
By combining label semantics with instance-level evidence under limited supervision, LEAP reduces ambiguity in the label space and improves final ICL accuracy. 
Extensive experiments across multiple large-label-space datasets and LLMs demonstrate the effectiveness of dynamic label retrieval and Label Card-enhanced decision making. 

\section{Acknowledgments}
This work is supported by the National Natural Science Foundation of China (NSFC): “Research on Understanding Ancient Characters Based on Multimodal Large Models” (Grant No. 62476111), the Scientific Research Project of the Education Department of Jilin Province (Grant No. JJKH20261299KJ), the Industry University Research Innovation Fund of the Ministry of Education project "Research and Application of an Integrated Teaching Model for Human centered Artificial Intelligence" (Grant No.2022XF017) and the National Natural Science Foundation of China (Grant No. 62606189).

\bibliography{aaai2027}
\clearpage
\appendix
\begin{figure*}[t]
    \centering
    \includegraphics[width=1\linewidth]{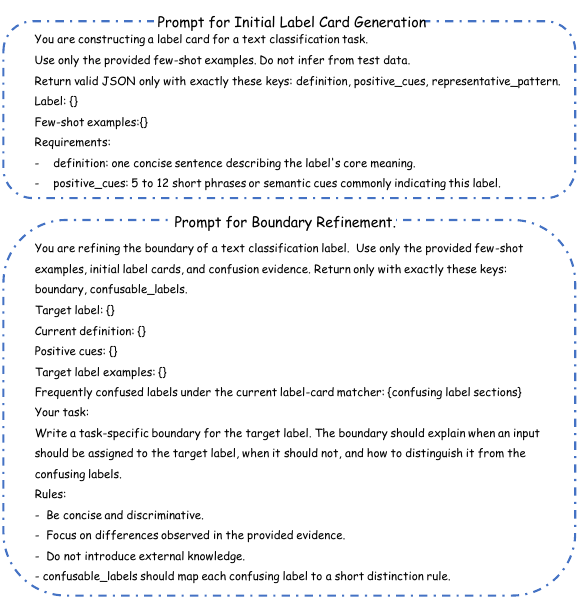}
    \caption{Prompts for label card construction. The top panel shows the prompt for initial label card generation, and the bottom panel shows the prompt for boundary refinement.}
    \label{fig:label_card_prompts}
\end{figure*}

\section{More Details} \label{app:details}
\subsection{The detailed prompts used for label card generation}

\noindent\textbf{Prompt for Initial Label Card Generation. }
For each label, we prompt an LLM to generate an initial label card using only the few-shot demonstrations of that label. 

\noindent\textbf{Prompt for Boundary Refinement.} After obtaining the initial label cards, we replay the few-shot demonstrations against the label cards to identify frequently confused labels. We then prompt the LLM to generate semantic boundaries. 

Figure~\ref{fig:label_card_prompts} illustrates the prompts used for initial label card generation and boundary refinement.

\subsection{Demonstration templates}
\begin{figure*}[t]
    \centering
    \includegraphics[width=1\linewidth]{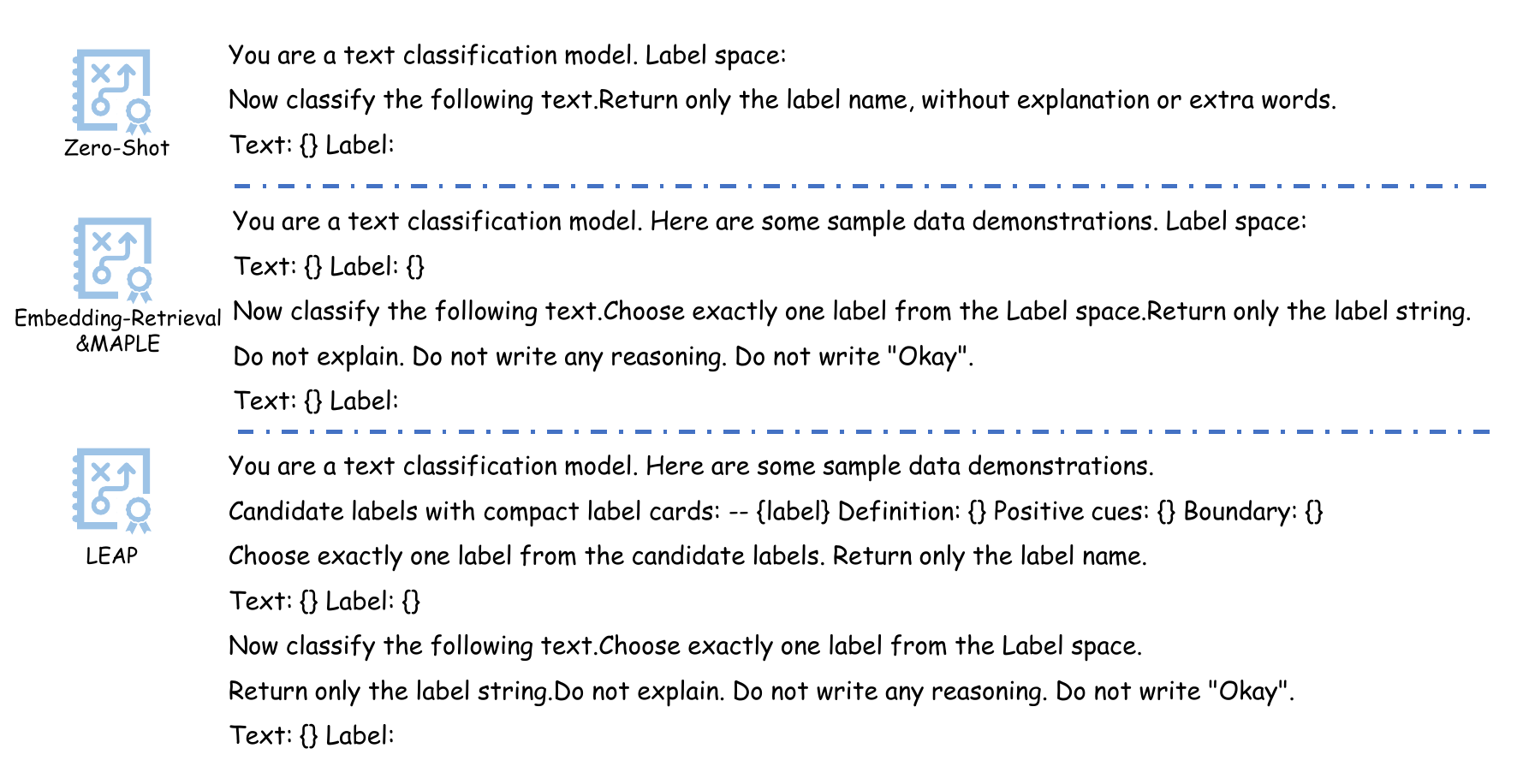}
    \caption{Prompt settings for different tasks.}
    \label{fig:prompts}
\end{figure*}
Figure~\ref{fig:prompts} illustrates prompts for different experiments. 

\subsection{Detail Information of datasets}
\noindent \textbf{Banking77 }~\cite{Casanueva2020} 
is a fine-grained single-domain intent classification dataset consisting of online banking customer-service queries annotated with 77 intent labels. 
It is designed to evaluate models under a realistic banking intent detection setting with many semantically close intent categories. 
We directly use the provided train/test CSV files without additional label filtering or overlap removal.

\noindent \textbf{GoEmotions }~\cite{demszky2020goemotions} 
is a fine-grained emotion classification dataset collected from Reddit comments, covering 27 emotion categories plus a neutral category. 
The original dataset is multi-label, where one comment may be associated with multiple emotions. 
To fit our single-label classification setting, we keep only single-label instances and remove multi-label examples, resulting in 28 labels in our experiments.

\noindent \textbf{HWU64 }~\cite{liu2021benchmarking} 
is a multi-domain intent classification dataset for home-assistant and task-oriented dialogue scenarios, covering user requests such as alarms, music, weather, calendar, email, and smart-home control. 
The original benchmark is commonly referred to as HWU64, although the released raw data contains more unique scenario-intent combinations. 
In our preprocessing, we construct labels by concatenating the scenario and intent fields and split the data by label, resulting in 64 labels in our local version.

\noindent \textbf{HuffPost }~\cite{misra2022news} 
News Category dataset contains news headlines and metadata from HuffPost, annotated with topical news categories such as politics, entertainment, travel, business, and style. 
We use the headline as the input text and the news category as the label. 
In our processed version, labels are lowercased and the current local split contains 41 categories.

\noindent \textbf{MASSIVE\_en } ~\cite{fitzgerald2023massive} 
is a multilingual virtual-assistant NLU dataset covering intent prediction and slot annotation across many languages. 
We use the English subset for intent classification, where utterances are labeled with virtual-assistant intents. 
In our processed version, we remove the label that is not consistently covered across splits, resulting in 59 intent labels.

\noindent \textbf{CLINC150 }~\cite{larson2019evaluation} 
is an intent classification dataset designed for task-oriented assistants, covering 150 in-scope intent classes across 10 domains. 
The original dataset also contains out-of-scope examples for OOS detection. 
Since our work focuses on closed-set large-label-space classification, we use only the 150 in-scope intent classes and convert the official data into text-label format.

\noindent \textbf{Redwood }~\cite{larson2022redwood} 
is a large-scale intent classification benchmark constructed by merging and de-conflicting intent categories from multiple existing intent datasets. 
It contains 451 intent categories and is designed to study large intent spaces with possible semantic collisions between labels. 
We canonicalize label names, and remove duplicate, empty, and train-test overlapping samples.

In addition to the dataset descriptions, we report the statistics of the processed data used in our experiments. 
For each dataset, the full training split is used only as the source pool for few-shot sampling, while the main experiments sample 10 labeled examples per class for retriever training and demonstration pool construction. 
Table~\ref{tab:dataset_statistics} summarizes the number of labels, the processed train/test sizes, and the resulting few-shot training size. 
Our later shot analysis further shows that LEAP can still provide consistent gains even under the extreme one-shot-per-class setting.
\begin{table}[t]
\centering
\small
\setlength\tabcolsep{5pt}
\renewcommand{\arraystretch}{0.9}
\begin{tabular}{lrrrr}
\toprule
Dataset & \#Labels & Train & Test & Few-shot Train \\
\midrule
Banking77 & 77 & 10,003 & 3,080 & 770 \\
GoEmotions & 28 & 36,308 & 4,590 & 280 \\
HuffPost & 41 & 38,329 & 4,259 & 410 \\
HWU64 & 64 & 23,116 & 2,600 & 640 \\
CLINC150 & 150 & 15,000 & 4,500 & 1,500 \\
MASSIVE\_en & 59 & 11,460 & 2,944 & 590 \\
Redwood & 451 & 51,081 & 9,451 & 4,510 \\
\bottomrule
\end{tabular}
\caption{Statistics of the processed datasets used in our experiments. Few-shot Train denotes the number of labeled examples sampled for retriever training and demonstration pool construction under the 10-shot-per-label setting.}
\label{tab:dataset_statistics}
\end{table}

\section{Detailed Experimental Results} \label{app:abl}

\subsection{Candidate Label Recall Analysis}
\begin{table*}[!t]
  \centering
  \small
  \setlength\tabcolsep{3pt}
  \renewcommand{\arraystretch}{0.85}
  \begin{tabular}{ccccccccc|c}
    \toprule
    Metric & Method & Banking77 & GoEmotions & HWU64 & HuffPost & MASSIVE\_en & CLINC150 & Redwood & Average \\
    \midrule
    \rowcolor[rgb]{ .859, .859, .859}
    \multicolumn{10}{c}{\texttt{Classification Accuracy}} \\
    Cls. Acc. & DeBERTa Classifier & 82.82 & 17.49 & 89.12 & 18.31 & 71.33 & 92.31 & 62.19 & 61.94 \\
    Cls. Acc. & QLMR & 83.70 & 34.86 & 88.42 & 38.39 & 77.55 & 93.44 & 83.40 & 71.39 \\
    \midrule

    \rowcolor[rgb]{ .859, .859, .859}
    \multicolumn{10}{c}{\texttt{Gold Recall at Fixed Top-K}} \\
    Top-5 & DeBERTa Classifier & 95.65 & 37.93 & 96.35 & 46.61 & 87.09 & 97.20 & 83.71 & 77.79 \\
    Top-5 & QLMR & 96.79 & 78.21 & 97.88 & 75.49 & 94.09 & 98.80 & 93.34 & 90.66 \\
    \midrule
    Top-10 & DeBERTa Classifier & 97.66 & 55.42 & 97.73 & 63.82 & 91.03 & 97.93 & 88.97 & 84.65 \\
    Top-10 & QLMR & 98.44 & 92.42 & 98.73 & 86.87 & 97.32 & 99.27 & 95.26 & 95.47 \\
    \midrule
    Top-20 & DeBERTa Classifier & 98.90 & 85.25 & 98.81 & 82.77 & 95.52 & 98.47 & 92.94 & 93.24 \\
    Top-20 & QLMR & 99.25 & 98.39 & 99.23 & 94.93 & 98.85 & 99.64 & 96.94 & 98.18 \\
    \midrule

    \rowcolor[rgb]{ .859, .859, .859}
    \multicolumn{10}{c}{\texttt{Dynamic Candidate Selection}} \\
    Dynamic & DeBERTa Classifier & 96.62$_{4.69}$ & 72.18$_{14.74}$ & 95.77$_{2.70}$ & 82.25$_{18.54}$ & 91.85$_{6.79}$ & 97.42$_{2.79}$ & 92.94$_{20}$ & 89.86$_{10.04}$ \\
    Dynamic & QLMR & 97.31$_{5.68}$ & 84.34$_{8.50}$ & 98.15$_{5.18}$ & 78.77$_{6.28}$ & 94.77$_{5.26}$ & 98.96$_{5.17}$ & 93.60$_{5.25}$ & 92.27$_{5.90}$ \\
    \bottomrule
  \end{tabular}
  \caption{Detailed candidate label recall analysis on each dataset. The subscript in the Dynamic rows denotes the average candidate label space size.}
  \label{tab:appendix_candidate_recall_detail}
\end{table*}

Table~\ref{tab:appendix_candidate_recall_detail} provides the detailed per-dataset results of the candidate label recall analysis. Overall, the QLMR achieves higher recall than the conventional DeBERTa classifier under most fixed Top-$K$ settings, especially on more challenging datasets such as GoEmotions and HuffPost, where directly predicting over the full label space is less reliable. This suggests that explicitly modeling the matching relationship between the query and label names provides a more effective retrieval signal than the query-only classification paradigm. Moreover, the dynamic selection strategy produces a compact candidate label space for the QLMR, with an average size of only 5.90 labels while maintaining 92.27\% gold-label recall. In contrast, the query-only classifier requires a much larger dynamic label space on some datasets, such as Redwood, to achieve comparable recall. These results further support the motivation of using query-label matching for constructing compact and high-recall candidate label spaces before the final ICL stage.

\subsection{Impact of Labeled Shots}
Table~\ref{tab:appendix_labeled_shots_detail} reports the detailed per-dataset results for the labeled-shot analysis. We vary the number of labeled examples per class from 1 to 20 and compare LEAP with the Embedding Retrieval baseline under two LLMs. All values are accuracy scores. Overall, LEAP consistently outperforms Embedding Retrieval across most datasets, models, and shot settings. The improvement is especially clear in low-shot settings, where label-space construction and label-card enhanced decision making provide more useful guidance than relying only on embedding-based demonstration retrieval.

\begin{table*}[!t]
  \centering
  \small
  \setlength\tabcolsep{5pt}
  \renewcommand{\arraystretch}{0.85}
  \begin{tabular}{ccccccccc|c}
    \toprule
    Method & Shots & Banking77 & GoEmotions & HWU64 & HuffPost & MASSIVE\_en & CLINC150 & Redwood & Average \\
    \midrule
    \rowcolor[rgb]{ .859, .859, .859} 
    \multicolumn{10}{c}{\texttt{Llama-3.2-3B}} \\
    Embedding-Retrieval & 1  & 71.46 & 17.12 & 74.73 & 34.94 & 71.06 & 85.53 & 69.88 & 60.67 \\
    LEAP & 1  & 78.18 & 23.59 & 85.81 & 37.33 & 74.59 & 90.00 & 77.36 & 66.69 \\
        \midrule
    Embedding-Retrieval & 5  & 83.77 & 21.94 & 84.85 & 38.51 & 74.08 & 93.09 & 83.50 & 68.53 \\
    LEAP & 5  & 85.71 & 31.94 & 89.12 & 42.40 & 78.46 & 93.73 & 84.92 & 72.33 \\    \midrule
    Embedding-Retrieval & 10 & 87.44 & 22.94 & 88.27 & 39.54 & 76.80 & 94.56 & 86.83 & 70.91 \\
    LEAP & 10 & 88.02 & 34.87 & 90.00 & 43.09 & 79.93 & 94.87 & 87.68 & 74.07 \\    \midrule
    Embedding-Retrieval & 15 & 88.38 & 24.10 & 88.85 & 40.46 & 78.80 & 95.02 & 88.61 & 72.03 \\
    LEAP & 15 & 89.32 & 32.85 & 91.73 & 44.73 & 81.28 & 95.33 & 89.37 & 74.94 \\    \midrule
    Embedding-Retrieval & 20 & 89.87 & 22.83 & 88.85 & 40.57 & 80.16 & 95.18 & 89.24 & 72.39 \\
    LEAP & 20 & 89.97 & 35.03 & 91.19 & 44.19 & 82.74 & 95.78 & 90.22 & 75.59 \\
    \midrule

    \rowcolor[rgb]{ .859, .859, .859} 
    \multicolumn{10}{c}{\texttt{Qwen3-8B}} \\
    Embedding-Retrieval & 1  & 75.97 & 30.48 & 83.62 & 36.75 & 76.56 & 89.51 & 70.56 & 66.21 \\
    LEAP & 1  & 82.50 & 35.23 & 87.65 & 39.94 & 81.25 & 93.62 & 80.67 & 71.55 \\\midrule 
    Embedding-Retrieval & 5  & 85.00 & 31.50 & 87.12 & 39.38 & 80.23 & 94.11 & 84.47 & 71.69 \\
    LEAP & 5  & 87.40 & 41.87 & 89.88 & 42.69 & 82.17 & 95.91 & 86.88 & 75.26 \\\midrule 
    Embedding-Retrieval & 10 & 88.15 & 30.46 & 88.88 & 40.60 & 81.59 & 95.53 & 87.49 & 73.24 \\
    LEAP & 10 & 88.21 & 42.05 & 90.19 & 43.84 & 83.02 & 96.36 & 89.09 & 76.11 \\\midrule 
    Embedding-Retrieval & 15 & 89.61 & 31.20 & 90.31 & 41.75 & 82.74 & 95.93 & 88.85 & 74.34 \\
    LEAP & 15 & 89.74 & 40.70 & 91.38 & 44.31 & 83.83 & 96.91 & 90.81 & 76.81 \\\midrule 
    Embedding-Retrieval & 20 & 89.58 & 30.87 & 90.73 & 42.78 & 83.59 & 96.22 & 89.51 & 74.75 \\
    LEAP & 20 & 90.32 & 40.85 & 91.77 & 45.67 & 84.14 & 97.02 & 91.33 & 77.30 \\
    \bottomrule
  \end{tabular}
  \caption{Detailed accuracy of labeled shots on each dataset.}
  \label{tab:appendix_labeled_shots_detail}
\end{table*}
\subsection{Impact of Demonstration Shots in the Prompt}
Table~\ref{tab:appendix_demo_shots_detail} reports the detailed per-dataset results for different numbers of in-context demonstrations. We vary the prompt demonstration budget among 5, 10, 30, 50, and 70 shots, and compare LEAP with the Embedding Retrieval baseline on Llama-3.2-3B and Qwen3-8B. The results show that increasing the number of demonstrations generally improves both methods when the prompt budget is small, while the gains become marginal when more demonstrations are added. Across almost all settings, LEAP consistently outperforms Embedding Retrieval under the same demonstration budget, indicating that the improvement comes from more effective prompt organization rather than simply using more demonstrations.

\begin{table*}[!t]
  \centering
  \small
  \setlength\tabcolsep{5pt}
  \renewcommand{\arraystretch}{0.85}
  \begin{tabular}{ccccccccc|c}
    \toprule
    Method & Shots & Banking77 & GoEmotions & HWU64 & HuffPost & MASSIVE\_en & CLINC150 & Redwood & Average \\
    \midrule
    \rowcolor[rgb]{ .859, .859, .859}
    \multicolumn{10}{c}{\texttt{Llama-3.2-3B}} \\
    Embedding-Retrieval & 5  & 86.43 & 21.17 & 87.62 & 38.84 & 74.47 & 94.09 & 85.31 & 69.70 \\
    LEAP                & 5  & 87.56 & 32.88 & 88.65 & 41.94 & 78.53 & 94.31 & 85.46 & 72.76 \\\midrule
    
    Embedding-Retrieval & 10 & 86.47 & 22.08 & 88.11 & 39.03 & 75.15 & 94.29 & 86.14 & 70.18 \\
    LEAP                & 10 & 87.67 & 33.77 & 88.92 & 42.20 & 78.70 & 94.84 & 86.89 & 73.28 \\\midrule
    
    Embedding-Retrieval & 30 & 87.44 & 22.94 & 88.27 & 39.54 & 76.8  & 94.56 & 86.83 & 70.91  \\
    LEAP                & 30 & 88.02 & 34.87 & 90.00 & 43.09 & 79.93 & 94.87 & 87.68 & 74.07 \\\midrule 
    
    Embedding-Retrieval & 50 & 88.47 & 24.15 & 89.69 & 39.77 & 77.41 & 95.00 & 87.64 & 71.73 \\
    LEAP                & 50 & 89.38 & 35.61 & 90.81 & 44.00 & 80.04 & 95.73 & 88.19 & 74.82 \\\midrule
    
    Embedding-Retrieval & 70 & 88.53 & 24.89 & 90.27 & 40.51 & 78.95 & 95.02 & 87.70 & 72.27 \\
    LEAP                & 70 & 89.55 & 36.48 & 90.96 & 44.58 & 80.38 & 95.76 & 88.41 & 75.16 \\\midrule

    \rowcolor[rgb]{ .859, .859, .859}
    \multicolumn{10}{c}{\texttt{Qwen3-8B}} \\
    Embedding-Retrieval & 5  & 86.66 & 29.85 & 88.50 & 38.34 & 79.25 & 93.38 & 85.17 & 71.59 \\
    LEAP & 5  & 86.88 & 42.31 & 89.85 & 42.69 & 81.90 & 95.93 & 88.63 & 75.46 \\\midrule
    Embedding-Retrieval & 10 & 88.02 & 30.35 & 88.85 & 39.77 & 80.03 & 94.51 & 86.54 & 72.58 \\
    LEAP & 10 & 88.15 & 42.35 & 89.85 & 43.23 & 82.24 & 96.33 & 88.55 & 75.81 \\\midrule
    Embedding-Retrieval & 30 & 88.15 & 30.46 & 88.88 & 40.60 & 81.59 & 95.53 & 87.49 & 73.24 \\
    LEAP & 30 & 88.21 & 42.05 & 90.19 & 43.84 & 83.02 & 96.36 & 89.09 & 76.11 \\\midrule
    Embedding-Retrieval & 50 & 88.08 & 30.52 & 88.85 & 41.58 & 82.13 & 95.73 & 87.68 & 73.51 \\
    LEAP & 50 & 88.31 & 43.44 & 89.96 & 43.67 & 83.42 & 96.13 & 89.13 & 76.29 \\\midrule
    Embedding-Retrieval & 70 & 88.12 & 30.92 & 89.19 & 41.25 & 82.44 & 96.09 & 87.65 & 73.67 \\
    LEAP & 70 & 88.41 & 43.81 & 90.35 & 43.44 & 83.29 & 96.38 & 89.15 & 76.40 \\
    \bottomrule
  \end{tabular}
  \caption{Detailed impact of the number of demonstrations in the prompt.}
  \label{tab:appendix_demo_shots_detail}
\end{table*}

\section{Inference Cost Analysis} 

LEAP introduces additional label-card evidence into the prompt, which increases the per-label prompt cost compared with using label names only. 
However, this cost is controlled by the compact candidate label space produced by the QLMR. 
Let $|C(x)|$ be the number of candidate labels for query $x$, and let $l_n$ and $l_c$ denote the average token length of a label name and a compact label card, respectively. 
The label-description cost of LEAP is approximately $O(|C(x)|l_c)$, while applying label cards to the full label space would require $O(|\mathcal{Y}|l_c)$. 
Since $|C(x)| \ll |\mathcal{Y}|$ in our experiments, candidate label retrieval makes label-card-enhanced prompting practical under a limited context budget.

\section{Limitations}

Despite its consistent improvements across multiple large-label-space classification datasets, LEAP has several limitations. \textbf{First}, LEAP is label-efficient rather than label-free, requiring a small number of labeled examples per class to train the QLMR and construct label cards. Performance may degrade when annotations are unavailable or highly noisy. \textbf{Second}, label-card construction relies on an external LLM. Although performed offline, its quality depends on the generator model and introduces additional preprocessing cost. \textbf{Third}, LEAP is bounded by candidate-retrieval recall. Because final prediction is restricted to the retrieved candidate set, an excluded gold label cannot be recovered. \textbf{Finally}, our experiments focus on English single-label classification. Further evaluation is needed in multilingual, long-document, and multi-label settings.






\end{document}